\documentclass{article}

\PassOptionsToPackage{round,sort&compress}{natbib}

\usepackage[preprint]{neurips_2026}

\usepackage[utf8]{inputenc} 
\usepackage[T1]{fontenc}    
\usepackage{hyperref}       
\usepackage{url}            
\usepackage{booktabs}       
\usepackage{amsfonts}       
\usepackage{nicefrac}       
\usepackage{microtype}      
\usepackage{xcolor}         

\usepackage{amsmath,amssymb}
\usepackage{graphicx}
\usepackage[capitalise,noabbrev]{cleveref}

\definecolor{cpInk}{HTML}{15181D}
\definecolor{cpMuted}{HTML}{62666F}
\definecolor{cpTeal}{HTML}{0F6B64}
\definecolor{cpIndigo}{HTML}{4A4FB0}
\definecolor{cpGrey}{HTML}{8E929B}
\definecolor{cpLightTeal}{HTML}{5FA8A0}
\definecolor{cpLightIndigo}{HTML}{8C8FD6}
\definecolor{cpGold}{HTML}{C9A96E}

\title{Interpreting a multi-device brain foundation model with the Jacobian lens}

\author{%
  Sabrina Henry \\
  School of Engineering and Physical Sciences\\
  Heriot-Watt University, UK \\
  \texttt{sjh9@hw.ac.uk} \\
    \And
  Matthew J. Brookes \\
  School of Physics and Astronomy\\
  University of Nottingham, UK \\
    \And
  Jonathan Leach \\
  School of Engineering and Physical Sciences\\
  Heriot-Watt University, UK \\
}

\begin{document}

\maketitle

\begin{abstract}
Brain activity can be measured with a range of recording devices, e.g.~electroencephalography (EEG), magnetoencephalography (MEG), intracranial EEG (iEEG), functional MRI (fMRI), and functional near-infrared spectroscopy (fNIRS). Although these can provide complementary views of the same underlying neural processes, analysis methods have largely been developed for each device in isolation. Recent foundation models trained on recordings from several devices offer a unified alternative, yet it remains unclear whether they learn representations common to these devices or encode each one separately. Here, we examine this question in the Universal Brain Model (UBM), which was pretrained on all five devices, with each training example coming from a single device. We adapt the Jacobian lens, a method developed to interpret language models, so that each layer of the UBM can be read in terms of the recorded brain signal. The lens closely predicts the signal decoded from the model's output at every layer, with a correlation of 0.93--0.99, and identifies a small set of directions on which this signal depends. We find that these directions are partly shared between EEG and both MEG and iEEG, with no evidence of this for fNIRS, and that matched directions tend to represent activity in the same frequency band. This sharing largely disappears when the weights of the model are randomised, but extends to EEG from other datasets, indicating that it is learned during training and does not require the devices to be recorded together. These results show that a foundation model can learn structure common to different devices without being trained to match simultaneous recordings, and demonstrate how the Jacobian lens can be adapted to examine what such models learn.
\end{abstract}
\section{Introduction}\label{sec:intro}

The wide range of devices developed to measure human brain activity has enabled a multi-scale view of brain function, from the millisecond dynamics recorded by EEG, MEG and intracranial EEG to the slower haemodynamic responses measured by fMRI and fNIRS. Conventional analyses of the data from these devices, such as spectral decomposition in predefined frequency bands~\citep{pfurtscheller1999erd} and general linear models~\citep{friston1994statistical}, rely on features chosen in advance and are often tailored to a single device. As datasets have grown in size, machine learning models have been developed to learn such features directly from the data, most often to decode stimuli, behaviour or clinical states from brain activity~\citep{schirrmeister2017deep, lawhern2018eegnet}. Models have been trained for various decoding tasks, such as reconstructing seen images~\citep{horikawa2017generic, benchetrit2024brain}, decoding perceived and typed language~\citep{defossez2023speech, levy2026typing}, restoring speech to paralysed patients~\citep{willett2023speech, metzger2023speech} and detecting seizures~\citep{dan2024szcore}. More recently, foundation models pretrained on large, unlabelled datasets have been proposed to learn general-purpose representations that can be adapted to many such tasks~\citep{jiang2024labram, elouahidi2025reve}. However, most remain restricted to a single device~\citep{huang2025meggpt, wang2025cbramod}, with a few recent models spanning two or three devices, such as EEG and MEG~\citep{xiao2025brainomni} or fMRI, EEG and MEG~\citep{guo2026brainof}. The most recent multi-device foundation model is the Universal Brain Model (UBM)~\citep{ubm2026} which extends this to five devices (EEG, MEG, intracranial EEG, fMRI and fNIRS), with a single transformer encoder pretrained on more than 100,000 hours of recordings from over 35,000 individuals, demonstrating increased performance on downstream decoding tasks over specialist models trained on a specific device and task. Although the UBM is trained on all five devices, each pretraining example comes from a single device, and no objective requires simultaneous recordings from different devices to agree~\citep{ubm2026}. This raises a question for the interpretability of such general models: when a single model reads the same brain through different devices, does it learn representations shared across devices, or does it keep a separate route for each?

An analogous question has been asked of multilingual language models, which are trained on text in many languages without being told that sentences in different languages can share a meaning. Using sparse dictionaries, \citet{lindsey2025biology} found that the features of a large language model are largely language-specific in its early and late layers but increasingly shared across languages in its middle layers, and \citet{harrasse2025multilingual} reported a similar shared middle with language-specific decoding in later layers. Brain foundation models invite the same question. Just as different languages can express the same meaning, different devices can record the same kinds of brain activity. A model trained on several devices could therefore represent this activity in a common way.

The authors of the UBM provide initial evidence on this question through post hoc analyses of the trained model. When finetuned, the UBM predicts the signal of one device from that of another recorded simultaneously, for example intracranial activity from scalp EEG, more accurately than a strong foundation model of the input device. However, presenting two simultaneously recorded devices together only improves decoding over the better single device in one of three datasets. The authors conclude that the UBM translates between devices but rarely combines them, and propose aligning simultaneous recordings during pretraining as a next step~\citep{ubm2026}. These findings describe what the UBM can do with each device, but not how the devices are represented inside it. Related evidence comes from other models too, \citet{shen2026brain4fms} found that EEG and intracranial EEG occupy largely overlapping subspaces in several brain foundation models, and in concurrent work, \citet{xiao2026brainomni2} found that a model trained on EEG, MEG and intracranial EEG relates them to similar cortical regions. It remains unclear how such sharing is organised across the layers of a model, and what it represents in the recorded signal.

Sparse autoencoders have recently been used to identify interpretable features in the embeddings of EEG foundation models~\citep{lehnschioler2026eegsae, cao2026perturbation}, but not for models trained across several brain-recording devices, and the features they recover must be interpreted post hoc. Linear probes avoid this by testing for information defined in advance, and when applied layer by layer they can show where that information becomes decodable, but do not confirm whether the model uses it. In language models, the Jacobian lens (J-lens)~\citep{gurnee2026jlens} offers an alternative by reading each layer in terms of its average linearised effect on the model's output vocabulary, so that directions are labelled by what they do to the output and can be intervened on directly. It has since been extended to image classifiers by replacing words with classes~\citep{murphy2026platonic}. In its original use, the J-lens averages over many token positions and prompts to identify a candidate \lq workspace' of directions that the model consistently relies on, rather than those specific to any one input. Subsequent theoretical work has shown that this averaging favours directions whose effect on the output is large and consistent across tokens and contexts, while suppressing those whose effect varies between them~\citep{ostrow2026mathematical}. This property makes the J-lens well suited to the question posed above. Averaging over the trials of each device separately identifies the directions that consistently shape its output, and comparing these directions between devices can show whether they are shared or whether each device follows a separate route. Unlike a language model, however, the UBM has no output vocabulary that can be easily interpreted, as it predicts discrete codes. 

Here, we adapt the Jacobian lens to the UBM by replacing the output vocabulary with a linear decoder of the recorded signal, fitted for each device. At every layer, the lens then gives a set of directions, each corresponding to a change in the decoded signal of that device. We first validate the lens, by testing whether it predicts the signal decoded from the final layer, and whether removing its directions from the model degrades that signal. We then describe the directions by the frequency content of the change they make, and compare them between devices. To test whether any sharing is learned, we repeat the comparison with decoders rotated at random or fitted to shuffled data, and with the weights of the UBM randomised. To our knowledge, this is the first use of the Jacobian lens to interpret a brain foundation model, and it allows us to examine, layer by layer, how a single model organises recordings from different devices.

\textbf{Our main contributions are as follows:}
\begin{itemize}
  \item We adapt the Jacobian lens to brain foundation models by replacing the unembedding matrix with a linear signal decoder for each device. From every layer of the UBM, the lens closely predicts the signal decoded from the final layer (correlation of 0.93--0.99).
  \item The decoded signal depends on a small set of the directions the lens finds. Removing them lowers its $R^2$ by 0.38--0.70, against at most 0.10 for random directions.
  \item Each direction can be read as a change in the decoded signal with a particular frequency content, which allows directions to be interpreted and compared between devices.
  \item We find that training leads the UBM to represent EEG along directions partly shared with MEG and intracranial EEG, and that matched directions tend to fall in the same frequency band. This sharing largely disappears with randomised weights, and does not require the devices to be recorded together.
\end{itemize}

\begin{figure}[t]
  \centering
  \includegraphics[width=\linewidth]{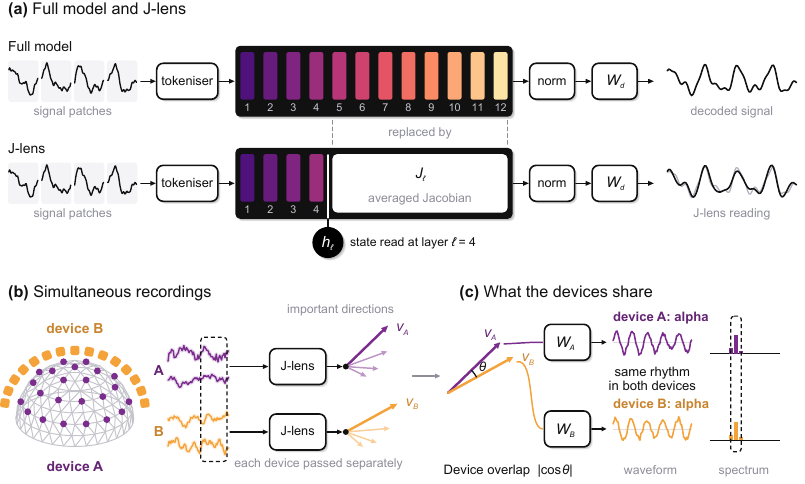}
    \caption{\textbf{Reading the Universal Brain Model with a Jacobian lens.} (a)~Top: signal patches from one device (one channel shown) pass through its tokeniser, the 12 encoder layers, the final normalisation and a linear decoder for that device, $W_d$. Bottom: the J-lens reads the state $h_\ell$ after layer $\ell$ (here $\ell = 4$) and replaces all later layers with one matrix, $J_\ell$, their Jacobian averaged over tokens and recordings. Its reading (black) approximates the decoded signal (grey); traces are schematic. (b)~Two devices, A and B, record at the same time, but each is passed through the model separately and has its own $J_\ell$ and decoder, giving its own set of important directions. One direction from each device, $v_A$ and $v_B$, is highlighted. (c)~The same two directions are compared by $|\cos\theta|$, where $\theta$ is the angle between them (not drawn to scale); each direction is paired with its best match in the other device. Read through each device's decoder as a 0.5-s waveform and its spectrum, this example pair falls in the same frequency band.}

  \label{fig:overview}
\end{figure}

\section{Methods}

Our approach is summarised in Figure~\ref{fig:overview}. A simultaneous recording from each device is passed separately through the frozen Universal Brain Model, and a linear decoder is fitted to the output of the model for each device. A Jacobian lens, computed separately for each device, then gives at every layer a set of directions through which that device drives its decoder. We test whether the decoded signal depends on these directions by removing them from the model, describe them by the frequency content of the change they make, and compare them between devices.

\subsection{Universal Brain Model}

We base this work on the Universal Brain Model (UBM)~\citep{ubm2026}, an encoder that reads recordings from five devices (EEG, MEG, intracranial EEG, fMRI and fNIRS) that each pass through independent device-specific tokenisers before passing through a shared transformer encoder, whose layers are common to all devices. The UBM is trained as a masked autoencoder on recordings from all five devices, but its pretraining treats each device's recordings separately and no training task requires simultaneous recordings from different devices to agree~\citep{ubm2026}. In this study we use the released base checkpoint of the UBM (12 layers and 85M parameters), which was trained on 61,000 of the 113,000 hours used in the full training.

\subsection{Datasets}\label{sec:datasets}

The datasets used in this work were chosen to match those on which~\citet{ubm2026} evaluated decoding from two simultaneously recorded devices: mental arithmetic from EEG and fNIRS~\citep{shin2017open}, mental workload from intracranial and scalp EEG~\citep{dimakopoulos2022information}, and motor execution from MEG and EEG~\citep{lin2025somatomotor}. In each dataset both devices record the same trials, with each trial providing two simultaneous views of the same brain activity. The mental arithmetic dataset contains EEG and fNIRS recorded simultaneously from 29 participants, who alternated between 10-s periods of mental arithmetic and rest. Each participant completed 60 trials, 30 per condition, across three sessions, giving 1,740 trials in total. In the mental workload dataset, intracranial and scalp EEG were recorded simultaneously from 15 patients with epilepsy performing a verbal working memory task, with each of 3,336 trials (77--382 per patient) labelled by memory load, the number of letters held in memory (4, 6 or 8). Finally, the motor execution dataset consists of MEG and EEG recorded simultaneously from 5 participants, who lifted their left index finger as quickly as possible after each electrical stimulation of the right median nerve at the wrist, with 2-s windows centred on each event labelled as stimulation or finger lift (1,208 windows, 240--244 per participant). Although each dataset is labelled by task, in this study we use only the signals recorded by the two devices, and leave the tasks to future work in which the signal decoder is replaced by a decoder of the task.

\subsection{Jacobian Lens}\label{sec:jlens}

The Jacobian lens (J-lens)~\citep{gurnee2026jlens} is an interpretability tool that reads a transformer's hidden-state activations in terms of their average effect on the model's output. In language models, the activations of the final layer are turned into language through the model's own unembedding matrix, which gives a score for every word in the vocabulary. To read an intermediate layer, the J-lens measures how a small change in that layer's activations affects the final layer. This is given by the Jacobian between the two layers, averaged over many inputs and token positions. Multiplying it by the unembedding matrix gives, for each word, the direction in the intermediate layer that on average most increases its score. As the output vocabulary of the UBM is a set of discrete codes that cannot be easily interpreted, we replace the unembedding matrix with a linear decoder for each device, which maps each final-layer token back to its own patch of signal (Section~\ref{sec:decoders}). Each direction then corresponds to a change in the decoded signal of that device.

For the devices studied here, each token of the UBM represents one channel over 0.5 s (EEG, MEG and intracranial EEG) or one source–detector pair over 2 s (fNIRS). In a language model, a change at one token can only affect that token and those after it. In the UBM, every token attends to every other in its window, so a change at one token can affect every output token. Following~\citet{gurnee2026jlens}, but summing over all output tokens $t'$ rather than only those from $t$ onwards, we compute for each device and layer

\begin{equation}
  J_\ell = \mathbb{E}_{p}\;\mathbb{E}_{t,\,\mathrm{trial} \in p}\left[\sum_{t'} \frac{\partial h_{\mathrm{final},t'}}{\partial h_{\ell,t}}\right],
  \label{eq:jacobian}
\end{equation}

where $h_{\ell,t}$ is the residual stream at token $t$ after the first $\ell$ of the 12 encoder layers, and $h_{\mathrm{final},t'}$ is that at token $t'$ after the final layer, before the final normalisation. The inner average is over every token $t$ in every trial of participant $p$, and the outer average is over participants. Register tokens, which do not correspond to a patch of signal, are left out of both the sum and the average.

To read a layer through the lens, we replace all subsequent layers with $J_\ell$, then apply the final normalisation and the device's decoder $W$,
\begin{equation}
  \mathrm{lens}(h_{\ell,t}) = W^{\top} \mathrm{norm}(J_\ell h_{\ell,t}),
  \label{eq:jlens}
\end{equation}

which gives the patch of signal predicted from $h_{\ell,t}$. The columns of $J_\ell^\top \mathrm{diag}(g)\,W$ give, for each sample of the patch, the direction in the residual stream that on average most increases it, summed over all patches in the window. Here, $g$ is the learned scale of the final normalisation; we leave out its division by the size of the residual stream, which differs between tokens. We summarise these columns by the left singular vectors of the matrix, which we call the directions of the lens. The important directions of a device are those that, taken in order of singular value, together account for 90\% of the variance of the lens reading. Including the average derivative of the division left these directions spanning almost the same space (mean cosine of the principal angles of at least 0.9998 at every layer, where 1 is identical). Layer 0 is the input to the encoder: the output of the device's tokeniser, with positional and device embeddings added. Unlike the recorded signal, it already lies in the residual stream shared by all devices. At layer 12, the output of the encoder, the Jacobian is the identity, so the lens is the decoder.

\subsection{Signal Decoder}\label{sec:decoders}

For each device, we fitted a linear decoder $W$ that maps the final layer of the UBM back to the recorded signal. It is a ridge regression from the residual stream at each final-layer token, after the final normalisation, to that token's own patch of signal, fitted with the UBM frozen. We use a linear decoder because the lens gives a single direction for each output only if the decoder has the same weights for every trial, as the unembedding matrix does. A non-linear decoder, such as an attentive probe, weights the tokens of each trial differently, so its directions would change from trial to trial.

The decoder enters the lens only after the final layer. At every earlier layer, the directions are carried back through the model's own averaged Jacobians, so they depend on how the UBM processes the signal and not on the decoder alone. In Section~\ref{sec:sharing}, we test whether the decoders or the architecture alone could produce sharing between devices. We repeat the comparison with the decoder of one device rotated at random, similar to the control used by~\citet{gurnee2026jlens}. This keeps the structure of the decoder but not where it points in the residual stream, so any remaining similarity comes from the layers that both devices pass through. We also repeat it with decoders fitted to randomly paired tokens and patches, and with new decoders fitted to the UBM with randomised weights.

As every direction is read through the decoder, we also tested whether it recovers the signal of unseen participants. We left out one participant at a time, fitted the decoder on the rest and scored it on the held-out participant with the coefficient of determination,
\begin{equation}
  R^2 = 1 - \frac{\sum (y - \hat{y})^2}{\sum (y - \bar{y})^2},
  \label{eq:r2}
\end{equation}

where $y$ is a sample of the recorded signal, $\hat{y}$ is the decoder's prediction of that sample, and $\bar{y}$ is the mean of that participant's recorded samples. Both sums are over every sample of a random subset of the held-out participant's patches. An $R^2$ of 1 is a perfect reconstruction, and 0 is no better than predicting the mean. As a control, we repeated this with tokens and patches paired at random during fitting.

\subsection{Frequency Content}\label{sec:bands}

Moving the residual stream along a direction of the lens adds a particular waveform to the decoded signal. The lens gives this waveform directly, as each of its directions is paired with the change it makes to the signal. We describe these waveforms by their frequency content, the convention for recordings from these devices. We took the Fourier transform of each waveform, which resolves frequencies in steps of 2~Hz for the 0.5-s patches of EEG, MEG and intracranial EEG, and summed its energy in the delta (2--4~Hz), theta (4--8~Hz), alpha (8--13~Hz), beta (13--30~Hz) and gamma (30--75~Hz) bands. Each band includes its lower edge but not its upper edge, so delta is a single bin at 2~Hz, which also captures slow drift. Each direction is assigned to the band holding most of its energy. To compare the balance of frequencies between devices, we applied the same transform to the lens reading of every patch, excluding the mean level. As the fNIRS signal measures slow haemodynamic responses, it cannot be described in the same frequency bands and is left out of this analysis.
\section{Results}

\subsection{Validation of the J-Lens}

The J-lens is a linear approximation of the UBM, so before using it to compare devices, we need to ensure that this approximation is accurate. We first check that the decoders recover the signal of each device, then that the lens matches the signal decoded from the final layer, and finally that the decoded signal depends on the directions the lens finds.

\subsubsection*{Decoder Performance}\label{sec:decoder_works}
The linear decoders recovered most of the recorded signal from the final layer of the UBM. Across held-out participants, the mean $R^2$ was 0.70 for EEG and 0.77 for MEG in the EEG--MEG recordings, 0.84 for both EEG and intracranial EEG in the EEG--iEEG recordings, and 0.80 for EEG and 0.98 for fNIRS in the EEG--fNIRS recordings. With tokens and patches paired at random during fitting, the $R^2$ was at most 0.003 for every device, so the recovery depends on each token carrying its own patch of signal. The directions of the lens can therefore be read as changes in the recorded signal of each device.

\subsubsection*{Agreement with the Decoded Signal}\label{sec:lensreads}

\begin{figure}[t]
  \centering
  \includegraphics[width=\linewidth]{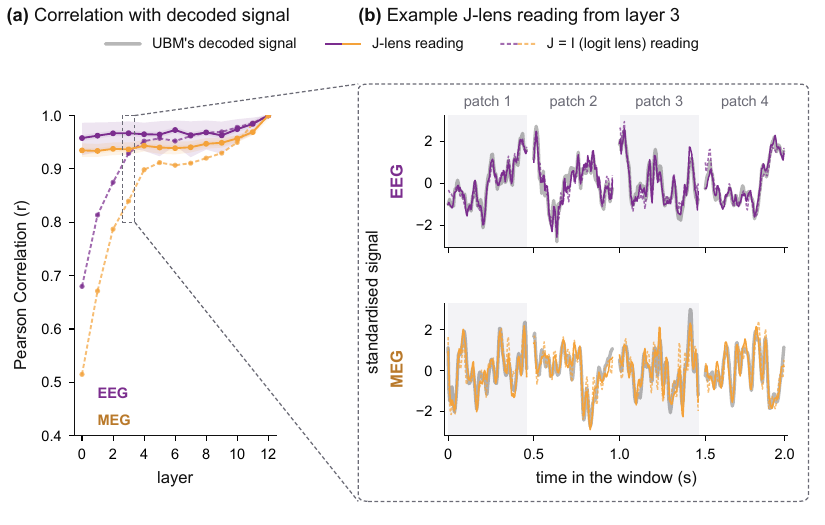}
    \caption{\textbf{Agreement between the J-lens reading and the decoded signal.} (a)~Correlation between the reading at each layer and the signal decoded from the final layer, for the EEG--MEG recordings. Solid lines show the J-lens and dashed lines the logit lens ($J_\ell = I$). Points show the median correlation over the tokens of a window, averaged over 1208~windows, and shaded bands the range over windows for the J-lens. The dashed box marks the layer shown in~(b). (b)~An example window and channel at layer~3, showing the decoded signal (grey), the J-lens reading (solid) and the logit-lens reading (dashed), each standardised within its patch.}

  \label{fig:lensreads}
\end{figure}

The J-lens replaces the remaining layers of the UBM with a single matrix, the averaged Jacobian. If this approximation is accurate, the signal it predicts from an intermediate layer should match the signal decoded after running the model to its final layer. We tested this at every layer on the three datasets of simultaneous recordings, using the Pearson correlation between the two signals within each patch. Figure~\ref{fig:lensreads} shows that the J-lens closely approximates the remaining layers of the UBM in the EEG--MEG recordings, with a correlation of 0.96--0.98 for EEG and 0.93--0.97 for MEG across layers. The match was specific to each patch: against a different patch from the same window, the correlation fell to 0.19--0.23 for EEG and 0.02--0.04 for MEG. By comparison, applying the decoder directly to each layer (the logit lens) is a poor approximation in the early layers, with a correlation of only 0.68 for EEG and 0.52 for MEG at layer~0, and approaches the J-lens only with depth. This is important because we compare devices at every layer, starting from the input to the encoder. The logit lens assumes that a direction means the same thing in every layer, which does not hold early in the model. The J-lens instead accounts for how the remaining layers transform each direction, so we use it throughout.

The J-lens was equally accurate for the other two datasets. Across layers, the correlation was 0.93--0.98 for EEG and 0.99 for intracranial EEG in the EEG--iEEG recordings, and 0.97--0.99 for EEG and 0.96--0.99 for fNIRS in the EEG--fNIRS recordings.

\subsubsection*{Removal of Lens Directions}\label{sec:removal}
\begin{figure}[t]
  \centering
  \includegraphics[width=\linewidth]{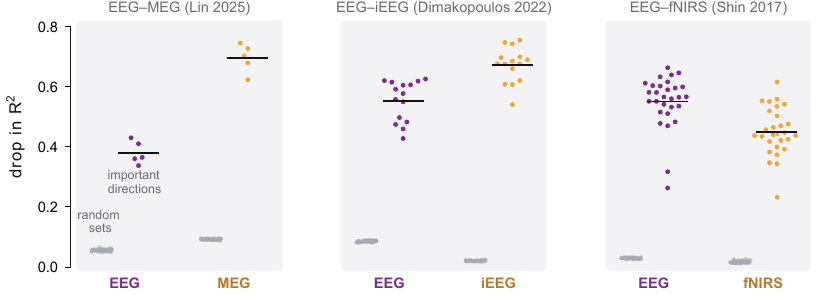}
  \caption{\textbf{Effect of removing the important J-lens directions.} Drop in the $R^2$ of the decoded signal when the important directions of a device are removed from the residual stream, averaged over layers~0--11. Coloured dots show participants and black bars their mean. Grey dots show the 100 random sets with the same number of directions, each averaged over participants and layers.}
  \label{fig:removal}
\end{figure}

Close agreement with the decoded signal does not confirm that the UBM itself depends on the directions the lens finds. To test this, we took the important directions of each device, those that together account for 90\% of the variance of the lens reading, and set them to their mean over the window at one layer at a time, running the remaining layers unchanged. As a control, we removed 100 sets of as many random directions, drawn from where the residual stream of the same device and layer varies and excluding the important directions. We used $R^2$ here because removal changes the amplitude and mean level of the signal, which the correlation ignores. The $R^2$ was computed over ten random windows per participant, so the starting values differ slightly from those of the decoders above.

Few directions were needed to account for the reading, from 2 for fNIRS to at most 22 for MEG, and removing them strongly degraded the decoded signal as shown in Figure~\ref{fig:removal}. Averaged over layers, the $R^2$ fell from 0.67 to 0.29 for EEG and from 0.79 to 0.09 for MEG in the EEG--MEG recordings, from 0.83 to 0.28 for EEG and from 0.86 to 0.19 for intracranial EEG in the EEG--iEEG recordings, and from 0.80 to 0.25 for EEG and from 0.98 to 0.53 for fNIRS in the EEG--fNIRS recordings. No random set lowered it by more than 0.10.

We compared the drop with the random median over participants using a two-sided Wilcoxon signed-rank test, as in~\citet{ubm2026}, and corrected the $p$ values for the twelve layers with the Holm method. The drop was larger for every participant at every layer in the EEG--iEEG and EEG--fNIRS recordings ($p < 0.001$). The EEG--MEG recordings have too few participants for this test, but averaged over layers, the drop was also larger for all five.

As a stricter control, we removed the same number of top principal components of the residual stream, the directions along which it varies most. These hold 19--56\% of its variance within a window, against 1--10\% for the important directions, yet removing them lowered the $R^2$ by less on average (0.11--0.37, against 0.38--0.70). The exception was some of the first four layers, mainly for EEG, where they lowered it as much or more. The decoded signal therefore depends on a small set of directions, which matter far more than their share of the variance suggests, and later layers do not fully make up for their loss.

\subsection{Representations in the UBM}\label{sec:representations}

With the J-lens validated, we characterise the directions it identifies for each device by their frequency content, and examine whether these directions are shared between devices.

\subsubsection*{Frequency Content of the J-Lens Directions}\label{sec:represent}

\begin{figure}[t]
  \centering
  \includegraphics[width=\linewidth]{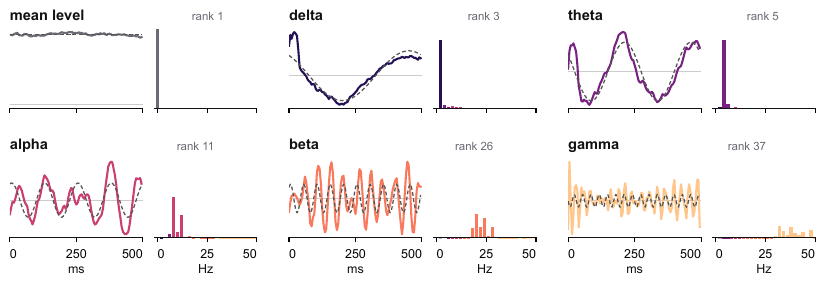}
  \caption{\textbf{Frequency content of the lens directions.} One example direction per frequency band, together with the mean level of the patch, for EEG at layer~4 (EEG--MEG recordings). For each direction, the left plot shows the change it makes to the decoded 0.5-s patch, and the right plot the share of its energy in each 2-Hz bin. The rank gives its position among all 100 directions, in order of singular value, of which the first 8 are important at this layer.}
  \label{fig:represent}
\end{figure}

A direction in the residual stream has no physical meaning on its own, but the change it makes to the decoded signal does. The lens gives this change for every direction, so the internal representations of the UBM can be read in terms of the signal itself. We describe each change by its frequency content (Section~\ref{sec:bands}), with examples for EEG at layer~4 shown in Figure~\ref{fig:represent}. Each direction adds a recognisable waveform to the signal, from a slow drift to faster oscillations, with a median of 84--94\% of its energy in a single frequency band. The directions can therefore be described in the same terms as the recordings, and compared between devices by the kind of activity they represent. This description does not depend on training, as directions were similarly concentrated when the weights of the UBM were randomised (73--96\%). What training changes is whether the directions are shared between devices, as we show in the next section.

The first direction is the exception, as it shifts the whole patch up or down and so carries its mean level. We exclude it from the analyses that follow, because the mean of each patch is removed from the pretraining targets of the UBM~\citep{ubm2026} and is not part of what it learns to predict. The mean level is a large part of the recorded signal, and this direction accounted for 16--77\% of the lens reading. The remaining directions still matter without it: removing them alone lowered the $R^2$ by 0.15--0.53, against at most 0.10 for random directions.

The balance of frequencies in the remaining directions differed between devices. At every layer, delta made up the largest share of the lens reading for EEG (roughly 40--55\%) and intracranial EEG (40--45\%), and alpha for MEG (roughly a third). Gamma made up only a few percent for any device, because the decoders recovered little of it: 12--13\% of the recorded gamma energy in the EEG--MEG recordings, against 78--95\% in the lower bands. The lens can therefore say little about faster activity.

\subsubsection*{Shared Directions Between Devices}\label{sec:sharing}

A central question for a multi-device model is whether it represents different devices along common directions or independently of one another. We addressed this by comparing the directions of EEG, excluding the mean level, with those of MEG, intracranial EEG and fNIRS. They can be compared directly, as every device is passed separately through the same frozen encoder and its directions lie in the same 768-dimensional space.

We used two measures, which both range from 0 to 1. The first compares individual directions. For each direction of EEG, we found the direction of the other device with the highest absolute cosine, and averaged these values from EEG to the other device and in reverse. This best-match $|\cos|$ is 1 when every direction has an exact partner and about 0.07 for random directions. The second compares the spaces that the directions span, using the mean cosine of the principal angles between them. It does not depend on how individual directions are paired, and is about 0.1 for random spaces.

\begin{figure}[t]
  \centering
  \includegraphics[width=\linewidth]{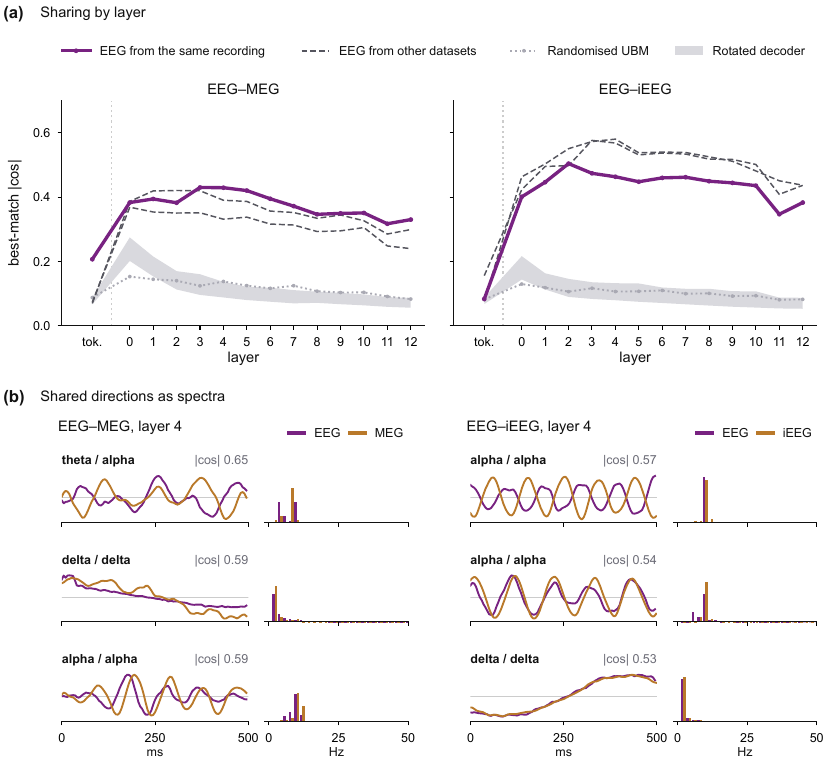}
  \caption{\textbf{Shared J-lens directions between devices.} (a)~Best-match $|\cos|$ between the important directions of EEG and those of MEG (left) or intracranial EEG (right), excluding the mean level, at each layer and for a decoder fitted directly to the input of the encoder (tok.). The solid line shows EEG from the same recordings as the other device, and the dashed lines EEG from each of the other two datasets, with the same number of directions. The shaded band shows the range with one decoder rotated at random, and the dotted line the UBM with randomised weights. (b)~The three closest pairs of directions at layer~4. Left, the change each direction makes to the decoded patch of its own device, scaled to a peak of 1; the sign of a direction is arbitrary. Right, the share of its energy in each 2-Hz bin. The bands of the two directions and their $|\cos|$ are given above each pair.}
  \label{fig:sharing}
\end{figure}

EEG shared directions with both MEG and intracranial EEG at every layer (Figure~\ref{fig:sharing}a). The best-match $|\cos|$ was 0.32--0.43 for EEG and MEG and 0.35--0.50 for EEG and intracranial EEG, overlapping the range between EEG from different datasets (0.32--0.60 with the same number of directions). The spaces they span were also similar, with a mean cosine of 0.40--0.59 and 0.47--0.69, respectively. The match is therefore substantial, but only partial.

Neither the decoders nor the architecture explains this sharing. The best-match $|\cos|$ never exceeded 0.27 when the decoder of one device was rotated at random, and averaged at most 0.15 when the decoders were fitted to randomly paired tokens and patches. The sharing was above both controls at every layer, whichever participant was left out of the analysis. With the weights of the UBM randomised, the best-match $|\cos|$ was only 0.08--0.15, and the mean cosine between spaces was 0.09--0.23 for EEG and MEG and 0.07--0.19 for EEG and intracranial EEG, although new decoders still recovered much of the signal ($R^2$ of 0.47--0.65). In that model, only EEG from different datasets remained similar (0.48--0.69), as expected when all EEG passes through the same tokeniser. The sharing between devices is therefore learned during training.

The sharing also grew within the encoder. With a decoder fitted directly to its input and to its output, so that no Jacobian is involved, the best-match $|\cos|$ rose from 0.21 to 0.33 for EEG and MEG, and from 0.08 to 0.38 for EEG and intracranial EEG.

It did not require the two devices to be recorded together. With the number of directions matched, EEG from the other datasets also shared directions with MEG (0.24--0.42) and intracranial EEG (0.41--0.58). Compared with the EEG recorded alongside each device, this was lower for MEG at most layers but higher for intracranial EEG at almost every layer, so recording the devices together gave no consistent advantage. The UBM therefore appears to represent kinds of activity that these devices have in common. As the lens averages over trials, it cannot show whether the UBM also represents the same moment of activity in a similar way across devices. EEG and fNIRS showed no sharing (0.03--0.06), although at most three directions per device remained to compare.

Shared directions also tended to change the signal in the same way. We paired each direction of EEG with a different direction of the other device, maximising the total $|\cos|$, and compared their frequency bands (Figure~\ref{fig:sharing}b). The two fell in the same band in 58\% of pairs for EEG and MEG and 78\% for EEG and intracranial EEG. This was well above the 26\% and 34\% expected if the bands of the two devices were independent, and above the 29\% and 31\% found with randomised weights. Training therefore leads the UBM to represent EEG along directions that are partly shared with MEG and intracranial EEG, and that tend to carry the same kind of activity, even though it is not trained to match simultaneous recordings.

\section{Discussion}

Each training example of the UBM comes from a single device, and no objective requires simultaneous recordings from different devices to agree~\citep{ubm2026}. Training nevertheless led it to represent EEG along directions partly shared with MEG and intracranial EEG, and these directions tend to carry the same kind of activity in both devices. This suggests that a model can learn structure common to different devices without being trained to match them, in agreement with recent evidence of shared representations in other models~\citep{shen2026brain4fms, xiao2026brainomni2}. This is important because simultaneous recordings are scarce, whereas recordings from each device on its own are far more abundant. Shared directions could allow a model to use what it learns from one device when reading another.

Several controls show that this sharing is learned. It does not come from the decoders, as it was weaker at every layer when they were rotated at random or fitted to randomly paired tokens and patches. Nor does it come from the architecture or from similarities between the signals, as it largely disappeared when the same recordings were passed through a UBM with randomised weights. It also does not depend on recording the devices together. EEG from other datasets, with different participants and tasks, shared directions with MEG and intracranial EEG to a similar degree. What the devices share therefore appears to be the kind of activity they record, rather than something specific to simultaneous recordings.

There are limits to what these results can show. Our controls show that the sharing is learned, but not which part of training produces it. The UBM also learns to predict features of the stimuli presented in some recordings, and as these targets are the same for every device, they may contribute to the sharing. This could be tested with a model pretrained without them. The EEG--MEG recordings come from only five participants, and are listed among the training datasets in the public code of the UBM, so the sharing should also be tested in larger datasets that the model has not seen. We found no evidence of sharing between EEG and fNIRS, although too few directions remained to draw a firm conclusion. The lens also describes only what the decoder can recover, which excludes most of the gamma band. Finally, we do not yet know whether the UBM uses the shared directions to perform a task, which could be tested by removing them while it does so.

The approach itself is general. The signal decoder could be replaced with a linear decoder of a stimulus or task, to test whether devices also share more abstract representations, such as those of a movement or of memory load. As it needs only a frozen model and a linear decoder of its output, the same questions can also be asked of other brain foundation models.

\section{Conclusion}
A single model trained on several brain-recording devices could represent them in a common way, or keep a separate route for each. By adapting the Jacobian lens to read the UBM in terms of the recorded signal, we find that its representations are partly shared. Training leads it to represent EEG along directions shared with MEG and intracranial EEG, and these directions tend to carry the same kind of activity in both devices. This common structure emerged without the UBM being trained to match simultaneous recordings. The lens therefore makes it possible to ask not only how well brain foundation models perform, but what they have learned about the activity they are trained on. This could guide the training of future models, by showing where abundant recordings from one device may help a model learn from a scarcer one.

\begin{ack}
This work was supported by the UK Quantum Technology Hub in Sensors Imaging and Timing (QuSIT), funded by EPSRC (EP/Z533166/1).
\end{ack}

{\small
\bibliographystyle{plainnat}
\bibliography{references}

@inproceedings{xiao2025brainomni,
  title     = {{BrainOmni}: A Brain Foundation Model for Unified {EEG} and {MEG} Signals},
  author    = {Xiao, Qinfan and Cui, Ziyun and Zhang, Chi and Chen, Siqi and Wu, Wen and Thwaites, Andrew and Woolgar, Alexandra and Zhou, Bowen and Zhang, Chao},
  booktitle = {Advances in Neural Information Processing Systems},
  volume    = {38},
  year      = {2025}
}

@inproceedings{jiang2024labram,
  title     = {Large Brain Model for Learning Generic Representations with Tremendous {EEG} Data in {BCI}},
  author    = {Jiang, Wei-Bang and Zhao, Li-Ming and Lu, Bao-Liang},
  booktitle = {International Conference on Learning Representations},
  year      = {2024}
}

@inproceedings{elouahidi2025reve,
  title     = {{REVE}: A Foundation Model for {EEG} -- Adapting to Any Setup with Large-Scale Pretraining on 25,000 Subjects},
  author    = {El Ouahidi, Yassine and Lys, Jonathan and Th{\"o}lke, Philipp and Farrugia, Nicolas and Pasdeloup, Bastien and Gripon, Vincent and Jerbi, Karim and Lioi, Giulia},
  booktitle = {Advances in Neural Information Processing Systems},
  volume    = {38},
  year      = {2025}
}

@inproceedings{wang2025cbramod,
  title     = {{CBraMod}: A Criss-Cross Brain Foundation Model for {EEG} Decoding},
  author    = {Wang, Jiquan and Zhao, Sha and Luo, Zhiling and Zhou, Yangxuan and Jiang, Haiteng and Li, Shijian and Li, Tao and Pan, Gang},
  booktitle = {International Conference on Learning Representations},
  year      = {2025}
}

@article{huang2025meggpt,
  title     = {{MEG-GPT}: A transformer-based foundation model for magnetoencephalography data},
  author    = {Huang, Rukuang and Cho, SungJun and Gohil, Chetan and Parker Jones, Oiwi and Woolrich, Mark},
  journal   = {Imaging Neuroscience},
  volume    = {4},
  pages     = {IMAG.a.1301},
  year      = {2026}
}

@article{lehnschioler2026eegsae,
  title     = {Mechanistic Interpretability of {EEG} Foundation Models via Sparse Autoencoders},
  author    = {Lehn-Schi{\o}ler, William and Kj{\ae}r, Magnus Ruud and Thapa, Rahul and Pedersen, Magnus Guldberg and Storgaard, Anton Mosquera and Williams, Nick and G{\u{a}}tej, Radu and Lehn-Schi{\o}ler, Tue and Beniczky, S{\'a}ndor and Puthusserypady, Sadasivan and Zou, James and Hansen, Lars Kai},
  journal   = {arXiv preprint arXiv:2605.13930},
  year      = {2026}
}

@article{cao2026perturbation,
  title     = {From Perturbation Sensitivity to Sparse Autoencoder Feature Interpretation: An {EEG} Foundation-Model Case Study},
  author    = {Cao, Yucong and Li, Chenqi and Zhu, Tingting},
  journal   = {arXiv preprint arXiv:2609.34091},
  year      = {2026}
}

@article{lindsey2025biology,
  title     = {On the Biology of a Large Language Model},
  author    = {Lindsey, Jack and Gurnee, Wes and Ameisen, Emmanuel and Chen, Brian and Pearce, Adam and Turner, Nicholas L. and Citro, Craig and Abrahams, David and Carter, Shan and Hosmer, Basil and Marcus, Jonathan and Sklar, Michael and Templeton, Adly and Bricken, Trenton and McDougall, Callum and Cunningham, Hoagy and Henighan, Thomas and Jermyn, Adam and Jones, Andy and Persic, Andrew and Qi, Zhenyi and Thompson, T. Ben and Zimmerman, Sam and Rivoire, Kelley and Conerly, Thomas and Olah, Chris and Batson, Joshua},
  journal   = {Transformer Circuits Thread},
  year      = {2025}
}

@article{friston1994statistical,
  title     = {Statistical parametric maps in functional imaging: a general linear approach},
  author    = {Friston, Karl J. and Holmes, Andrew P. and Worsley, Keith J. and Poline, J.-P. and Frith, Chris D. and Frackowiak, Richard S. J.},
  journal   = {Human Brain Mapping},
  volume    = {2},
  number    = {4},
  pages     = {189--210},
  year      = {1994},
  publisher = {Wiley Online Library}
}

@article{pfurtscheller1999erd,
  title     = {Event-related {EEG/MEG} synchronization and desynchronization: basic principles},
  author    = {Pfurtscheller, Gert and Lopes da Silva, Fernando H.},
  journal   = {Clinical Neurophysiology},
  volume    = {110},
  number    = {11},
  pages     = {1842--1857},
  year      = {1999}
}

@article{horikawa2017generic,
  title     = {Generic decoding of seen and imagined objects using hierarchical visual features},
  author    = {Horikawa, Tomoyasu and Kamitani, Yukiyasu},
  journal   = {Nature Communications},
  volume    = {8},
  number    = {1},
  pages     = {15037},
  year      = {2017}
}

@inproceedings{benchetrit2024brain,
  title     = {Brain decoding: toward real-time reconstruction of visual perception},
  author    = {Benchetrit, Yohann and Banville, Hubert and King, Jean-R{\'e}mi},
  booktitle = {International Conference on Learning Representations},
  year      = {2024}
}

@article{defossez2023speech,
  title     = {Decoding speech perception from non-invasive brain recordings},
  author    = {D{\'e}fossez, Alexandre and Caucheteux, Charlotte and Rapin, J{\'e}r{\'e}my and Kabeli, Ori and King, Jean-R{\'e}mi},
  journal   = {Nature Machine Intelligence},
  volume    = {5},
  number    = {10},
  pages     = {1097--1107},
  year      = {2023}
}

@article{levy2026typing,
  title     = {Noninvasive decoding of typed sentences from human brain activity},
  author    = {L{\'e}vy, Jarod and Zhang, Mingfang and Pinet, Svetlana and Rapin, J{\'e}r{\'e}my and Banville, Hubert and d'Ascoli, St{\'e}phane and King, Jean-R{\'e}mi},
  journal   = {Nature Neuroscience},
  volume    = {29},
  number    = {10},
  pages     = {2438--2444},
  year      = {2026}
}

@article{willett2023speech,
  title     = {A high-performance speech neuroprosthesis},
  author    = {Willett, Francis R. and Kunz, Erin M. and Fan, Chaofei and Avansino, Donald T. and Wilson, Guy H. and Choi, Eun Young and Kamdar, Foram and Glasser, Matthew F. and Hochberg, Leigh R. and Druckmann, Shaul and others},
  journal   = {Nature},
  volume    = {620},
  number    = {7976},
  pages     = {1031--1036},
  year      = {2023}
}

@article{metzger2023speech,
  title     = {A high-performance neuroprosthesis for speech decoding and avatar control},
  author    = {Metzger, Sean L. and Littlejohn, Kaylo T. and Silva, Alexander B. and Moses, David A. and Seaton, Margaret P. and Wang, Ran and Dougherty, Maximilian E. and Liu, Jessie R. and Wu, Peter and Berger, Michael A. and others},
  journal   = {Nature},
  volume    = {620},
  number    = {7976},
  pages     = {1037--1046},
  year      = {2023}
}

@article{dan2024szcore,
  title     = {{SzCORE}: Seizure community open-source research evaluation framework for the validation of electroencephalography-based automated seizure detection algorithms},
  author    = {Dan, Jonathan and Pale, Una and Amirshahi, Alireza and Cappelletti, William and Ingolfsson, Thorir Mar and Wang, Xiaying and Cossettini, Andrea and Bernini, Adriano and Benini, Luca and Beniczky, S{\'a}ndor and others},
  journal   = {Epilepsia},
  volume    = {66},
  number    = {S3},
  pages     = {14--24},
  year      = {2024}
}

@article{schirrmeister2017deep,
  title     = {Deep learning with convolutional neural networks for {EEG} decoding and visualization},
  author    = {Schirrmeister, Robin Tibor and Springenberg, Jost Tobias and Fiederer, Lukas Dominique Josef and Glasstetter, Martin and Eggensperger, Katharina and Tangermann, Michael and Hutter, Frank and Burgard, Wolfram and Ball, Tonio},
  journal   = {Human Brain Mapping},
  volume    = {38},
  number    = {11},
  pages     = {5391--5420},
  year      = {2017}
}

@article{lawhern2018eegnet,
  title     = {{EEGNet}: a compact convolutional neural network for {EEG}-based brain--computer interfaces},
  author    = {Lawhern, Vernon J. and Solon, Amelia J. and Waytowich, Nicholas R. and Gordon, Stephen M. and Hung, Chou P. and Lance, Brent J.},
  journal   = {Journal of Neural Engineering},
  volume    = {15},
  number    = {5},
  pages     = {056013},
  year      = {2018}
}

@inproceedings{guo2026brainof,
  title     = {{Brain-OF}: An Omnifunctional Foundation Model for {fMRI}, {EEG} and {MEG}},
  author    = {Guo, Hanning and Bi, Hanwen and Abdellatif, Farah and Galbenus, Andrei and Shah, Jon N. and Morrison, Abigail and Dammers, J{\"u}rgen},
  booktitle = {Advances in Neural Information Processing Systems},
  year      = {2026}
}

@article{harrasse2025multilingual,
  title     = {Tracing Multilingual Representations in {LLMs} with Cross-Layer Transcoders},
  author    = {Harrasse, Abir and Draye, Florent and Pandey, Punya Syon and Jin, Zhijing and Sch{\"o}lkopf, Bernhard},
  journal   = {arXiv preprint arXiv:2511.10840},
  year      = {2025}
}

@article{gurnee2026jlens,
  title     = {Verbalizable Representations Form a Global Workspace in Language Models},
  author    = {Gurnee, Wes and Sofroniew, Nicholas and Pearce, Adam and Piotrowski, Mateusz and Kauvar, Isaac and Chen, Runjin and Soligo, Anna and Bogdan, Paul and Ong, Euan and Wang, Rowan and Thompson, Ben and Abrahams, David and Kantamneni, Subhash and Ameisen, Emmanuel and Batson, Joshua and Lindsey, Jack},
  journal   = {arXiv preprint arXiv:2607.15495},
  year      = {2026}
}

@article{murphy2026platonic,
  title     = {The {Platonic Representation Hypothesis} in {Jacobian}-Space: Language and Vision Models Agree Approximately Up to a Rotation},
  author    = {Murphy, Ross and Brostow, Gabriel},
  journal   = {arXiv preprint arXiv:2611.33304},
  year      = {2026}
}

@article{ostrow2026mathematical,
  title     = {A Mathematical Theory of the {J}acobian Lens},
  author    = {Ostrow, Mitchell and Qian, Daoyuan and Liu, Toni and Fiete, Ila},
  journal   = {arXiv preprint arXiv:2610.31955},
  year      = {2026}
}

@article{shin2017open,
  author    = {Shin, Jaeyoung and von L{\"u}hmann, Alexander and Blankertz, Benjamin and Kim, Do-Won and Jeong, Jichai and Hwang, Han-Jeong and M{\"u}ller, Klaus-Robert},
  title     = {Open Access Dataset for {EEG+NIRS} Single-Trial Classification},
  journal   = {IEEE Transactions on Neural Systems and Rehabilitation Engineering},
  volume    = {25},
  number    = {10},
  pages     = {1735--1745},
  year      = {2017}
}

@article{dimakopoulos2022information,
  author    = {Dimakopoulos, Vasileios and M{\'e}gevand, Pierre and Stieglitz, Lennart H. and Imbach, Lukas and Sarnthein, Johannes},
  title     = {Information flows from hippocampus to auditory cortex during replay of verbal working memory items},
  journal   = {eLife},
  volume    = {11},
  pages     = {e78677},
  year      = {2022}
}

@misc{lin2025somatomotor,
  author    = {Lin, Fa-Hsuan and von Pechmann, Deirdre Foxe and Lankinen, Kaisu and Ahlfors, Seppo and Rosen, Bruce and Ahveninen, Jyrki and H{\"a}m{\"a}l{\"a}inen, Matti and Raij, Tommi},
  title     = {somatomotor},
  howpublished = {OpenNeuro, dataset ds006035, version 1.0.0},
  year      = {2025}
}

@article{shen2026brain4fms,
  title     = {{Brain4FMs}: A Benchmark of Foundation Models on Electrical Brain Signals},
  author    = {Shen, Fanqi and Chen, Junru and Yang, Enhong and Li, Jiahe and Pan, Xiaoran and Yuan, Zhizhang and Meng, Li and Yang, Yang},
  journal   = {arXiv preprint arXiv:2602.11558},
  year      = {2026}
}

@article{xiao2026brainomni2,
  title     = {A generalisable foundation model of human electrophysiology with a shared cortical representation},
  author    = {Xiao, Qinfan and Yuan, Zheqi and Zhuang, Jimin and Zhai, Zhonghao and Zhang, Chao and Wu, Wen and Cao, Yifu and Ding, Ming and Xie, Xing and Zhou, Bowen and Li, Yuanning and Thwaites, Andrew and Zhang, Chao},
  journal   = {arXiv preprint arXiv:2612.34320},
  year      = {2026}
}

@article{ubm2026,
  title     = {{Universal Brain Model}: scaling a single architecture across recording devices},
  author    = {Banville, Hubert and d'Ascoli, St{\'e}phane and Dahan, Simon and Gadonneix, Julien and Aristimunha, Bruno and Benchetrit, Yohann and Guetschel, Pierre and Rapin, J{\'e}r{\'e}my and Careil, Marl{\`e}ne and L{\'e}vy, Jarod and others},
  journal   = {arXiv preprint arXiv:2612.34411},
  year      = {2026}
}
}

\end{document}